%% file: main.tex
\documentclass[letterpaper, 10 pt, conference]{ieeeconf}  

\IEEEoverridecommandlockouts                              

\usepackage{cite}
\usepackage{amsmath,amssymb,amsfonts}
\usepackage{graphicx}
\usepackage{textcomp}
\usepackage{xcolor}

\usepackage{import} 
\usepackage{subcaption}

\usepackage{algorithm}
\usepackage{algpseudocode}
\usepackage{amsmath}

\title{\LARGE \bf Safe Recovery from Uncertainty for Learned Robot Policies using Jacobian Descent\\

\author{Wilbert P. Empleo, Angel M. M. Quesada, Chengyandan Shen, and Iñigo Iturrate%
\thanks{All authors are with SDU Robotics, 
Maersk McKinney Møller Institute, 
University of Southern Denmark, Odense, Denmark.
(e-mail: wilb@mmmi.sdu.dk;
que@mmmi.sdu.dk;
yandan0421@gmail.com;
inju@mmmi.sdu.dk).}}

}

\begin{document}

\maketitle
\thispagestyle{empty}
\pagestyle{empty}

\begin{abstract}
Generalization to states outside of the training data distribution (OOD) is a major challenge in robot learning, as policy performance tends to degrade in these states and can violate safety. Existing work in uncertainty-aware robot learning proposes to recover by performing gradient descent towards lower uncertainty in-distribution (ID) states. Yet this approach fails under ambiguity in the observation dimensions, which is common in many real-world tasks. We model recovery as Jacobian multi-objective optimization, allowing us to resolve dimensional ambiguity using a learnable aggregator function. We show how Hamilton-Jacobi reachability can provide formal guarantees that the recovery will converge to ID states in finite time, given that the initial OOD state is within a reachable set.
We also investigate the influence of uncertainty representation on recovery -- a point which has been neglected in prior work. Our evaluation shows that recovery is highly dependent on a smooth uncertainty landscape: ensemble models and Gaussian processes (GP) successfully recover, while evidential deep learning (EDL), which shows discontinuous gradient fields, fails. 
Empirical results across multiple experiments in simulation and on a real robot platform show that our proposed Jacobian-descent strategy successfully disambiguates entangled observation dimensions where gradient-descent fails, improving policy performance by 58 -- 77\% in OOD scenarios without additional data collection, corrective sampling, or retraining. 
\end{abstract}


\section{Introduction}

\import{sections/}{Introduction}

\section{Related Works}

\import{sections/}{Related_Works}

\section{Preliminaries}

\import{sections/}{Preliminaries}

\section{Methodology}
    \import{sections/}{Methodology}

\section{Experiments}
     \import{sections/}{Experiment}

\section{Limitations}
     \import{sections/}{Limitations}

\section{Conclusion}
     \import{sections/}{Conclusion_and_Discussion}

\bibliographystyle{ieeetr}
\bibliography{references}

\end{document}

%% file: sections/Introduction.tex
\begin{figure*}
      \centering
      \includegraphics[width=1.0\linewidth]{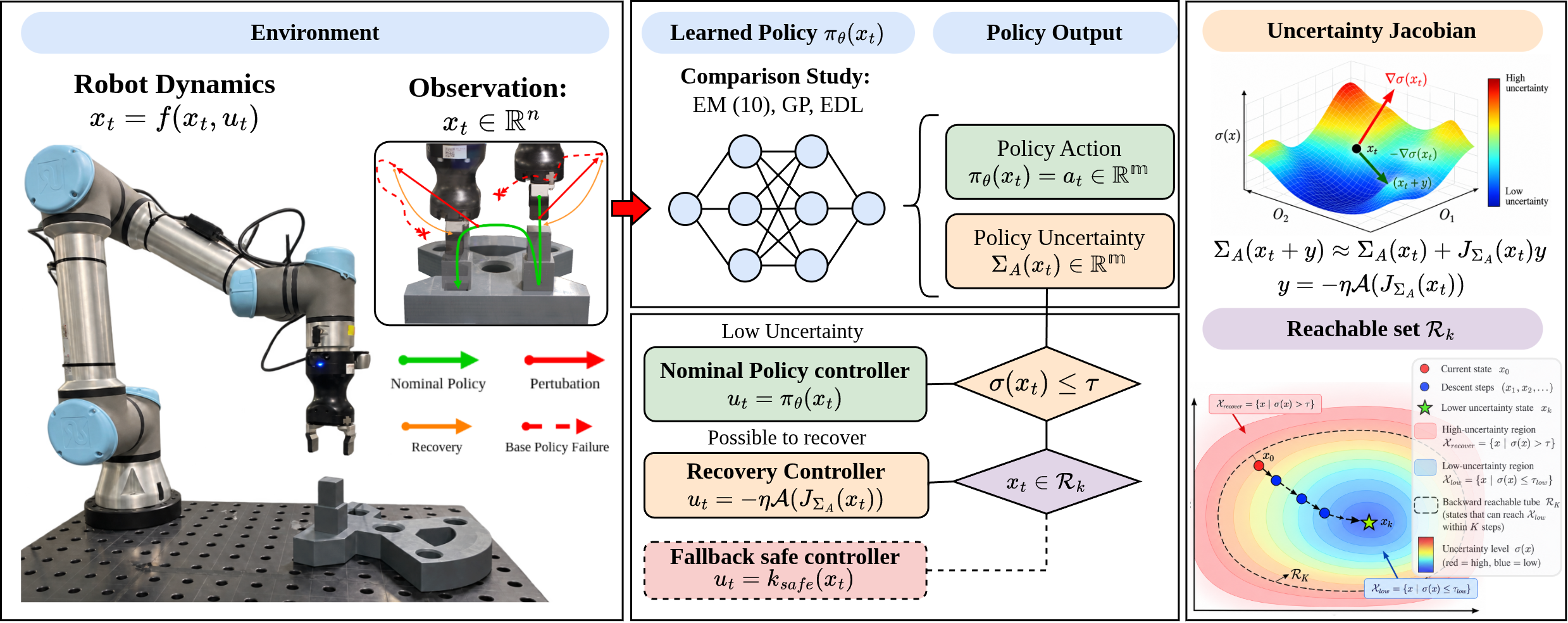}
    \caption{\textbf{System Overview:} We propose a Reachability Guided Recovery Strategy based on Uncertainty Quantification for three different architecture types (Ensemble models, Gaussian Processes, and Evidential Deep Learning). We explore different uncertainty representations and calculate the reachable set of our system under OOD scenarios. Finally, we validate the methodology on a real robot task.}
    \label{fig:system_diagram}
\end{figure*}

Robotic learning has achieved impressive results in real-world tasks, demonstrating robustness and dexterity in long-horizon behaviors. Methods like diffusion policy \cite{chi2024diffusionpolicy}, flow matching \cite{zhang2024flowpolicyenablingfastrobust}, and autoregressive transformers \cite{black2026pi0visionlanguageactionflowmodel} have shifted the burden of manual control design to data-driven end-to-end learning. However, these approaches typically assume that training and deployment conditions are statistically similar, i.e., In Distribution (ID).
In practice, learned control policies frequently encounter Out-of-Distribution (OOD) states, i.e., situations that deviate from the training distribution. Operating in OOD regions degrades both policy performance and safety. Current approaches leverage Human-In-the-Loop to provide corrective demonstrations \cite{HG_DAgger_8793698, laskey2017dartnoiseinjectionrobust}, after which models are retrained. However, collecting additional expert demonstrations is both resource-intensive and time-consuming. Therefore, a growing body of work focuses on leveraging the estimated epistemic uncertainty, i.e., model uncertainty, in a model's predictions to steer the base policy to avoid OOD states \cite{sun2025latent, seo2025uncertaintyawarelatentsafetyfilters, reichlin2022manifoldrecoveringoutofdistributionstates, gao2025outofdistributionrecoveryobjectcentrickeypoint}.

However, explicitly defining recovery strategies as an \textit{uncertainty gradient descent} problem remains challenging, especially in high-dimensional, non-one-to-one couplings, e.g., force-torque couplings or image embeddings for robotic translation commands, where uncertainty may be conflicting. To address these challenges, we propose a methodology that directly applies an Uncertainty Jacobian Descent step as a recovery action for a dynamical system, resolving ambiguity in cases of conflicting uncertainty couplings. See Fig. \ref{fig:system_diagram}. We use “low uncertainty” to denote states where the learned policy is safe under a chosen epistemic threshold; this differs from task-level physical safety. For the low-dimensional particle-integrator setting, we also show how Hamilton-Jacobi reachability can certify recovery from high-uncertainty states to this low-uncertainty set under the stated dynamics model.

\textbf{Our main contributions are as follows:}
1) We formulate an Uncertainty Jacobian, which encodes the effect that changes in the policy input space have on the output uncertainty, and allows us to distinguish this along different input and output dimensions.
2) We demonstrate the feasibility of using Uncertainty Jacobian Descent for recovering from \textit{high uncertainty regions} to \textit{low uncertainty regions}, even for worst-case scenarios where one dimension is underexplored. Using an aggregation function, we can resolve ambiguities across different uncertainty dimensions in tasks with non-one-to-one mappings between input and output dimensions.
3) In an experiment, we show how Hamiltonian-Jacobi reachability analysis can provide formal guarantees on recovery within a reachable set.
4) We validate our approach on one simulated benchmark and two real-robot peg-in-hole tasks, showing that our method can improve policy success by 60\%–70\% in OOD scenarios. We also present a comparison study comparing three uncertainty quantification methods. Compared with scalar uncertainty-gradient recovery, the proposed Jacobian formulation preserves the uncertainty contribution of each action dimension before aggregation, enabling it to choose which uncertainty  term to minimize in a task-specific manner when there are conflicting uncertainties, i.e., when minimizing uncertainty in one dimension maximizes it in another.

%% file: sections/Related_Works.tex
Various methodologies attempt to provide safety guarantees for learned autonomous policies by using Uncertainty Quantification \cite{gao2025comprehensive, sinha2022system} as a proxy for model-state safety, i.e., \textit{``States with higher uncertainty are potentially more unsafe''}. By minimizing uncertainty, a recovery policy can be defined \cite{gao2025outofdistributionrecoveryobjectcentrickeypoint} that brings the system from OOD states back to ID states \cite{reichlin2022manifoldrecoveringoutofdistributionstates}. Some approaches utilize object pose estimation to preprocess their state space \cite{gao2025outofdistributionrecoveryobjectcentrickeypoint}, whereas \cite{reichlin2022manifoldrecoveringoutofdistributionstates, sun2025latent, seo2025uncertaintyawarelatentsafetyfilters} learn a dynamics model (world model) from training data. Other methodologies draw inspiration from control theory, e.g., Control Barrier Functions \cite{sun2025latent, seo2025uncertaintyawarelatentsafetyfilters}, ensuring that unsafe states are not reached. 
However, these methods are only as reliable as the world models or uncertainty estimates on which they depend. Learned world models require strong generalization to avoid hallucinating inaccurate state transitions, yet OOD generalization remains a fundamental challenge \cite{zhang2024whalegeneralizablescalableworld}. Additionally, uncertainty estimates can be limited by the underlying representation \cite{ataei2024dadeewellcalibrateduncertaintyquantification}, which affects the recovery policy. In other words, uncertainty can indicate that an agent is \textit{``lost''}, but it does not always describe a path back to \textit{``familiarity''}, especially when multiple competing sources of uncertainty exist across different state or action dimensions. Thus, a gap remains: empirical uncertainty-based recovery lacks guarantees, especially when uncertainties compete (e.g., reducing torque uncertainty may increase Cartesian position uncertainty). Our method addresses this gap in two restricted but explicit ways: first, it uses a Jacobian representation rather than a scalar uncertainty gradient so that competing uncertainty dimensions can be aggregated according to a task-specific coupling; second, it uses HJ reachability to certify low-dimensional recovery sets under known dynamics \cite{wang2025safeperformantdeploymentautonomous, HJR_8263977}, and combines this with uncertainty-guided Jacobian descent to resolve ambiguity among uncertainty dimensions \cite{quinton2025jacobiandescentmultiobjectiveoptimization}.

%% file: sections/Preliminaries.tex
\subsection{Uncertainty Quantification}
Standard loss minimization, e.g., $J(w) = \frac{1}{N} \sum_i \|y_i - f(\mathbf{x}_i; w)\|^2$, provides point estimates but no measure of predictive uncertainty. Uncertainty quantification (UQ) aims to estimate the uncertainty in a model's predictions and, in some cases, separate aleatoric (data-inherent) from epistemic (model) uncertainty. To formalize, consider a supervised regression task with dataset $\mathcal{D} = \{ \mathbf{x}_i, y_i \}_{i=1}^N$, where $y_i = f(\mathbf{x}_i) + \epsilon$ and $\epsilon \sim \mathcal{N}(0, \sigma^2)$. The ultimate goal is the predictive distribution $p(y_* \mid \mathbf{x}_*, \mathcal{D})$. We consider three distinct UQ methodologies, outlined below.

\subsection{Ensemble Models}
By training $M$ models with parameter sets $\theta_1, \theta_2, \dots, \theta_M$, each with different initial conditions (e.g., random weight initialization), uncertainty can be recovered: for ID inputs, all $M$ models have seen similar training examples and converge to approximately the same prediction, resulting in low variance across the ensemble. For OOD inputs, however, the models generalize differently due to their distinct initializations, leading to divergent predictions. The degree of \textit{disagreement} among the models serves as a proxy for uncertainty. For deterministic models, this generalizes to averaging the outputs themselves: $\hat{y}(x) = \frac{1}{M} \sum_{i=1}^{M} f_{\theta_i}(x)$, where $f_{\theta_i}: \mathbb{R}^n \to \mathbb{R}^m$ is the prediction function of the $i$-th model. Let the ensemble's mean prediction be $\bar{y}(x) = \frac{1}{M} \sum_{i=1}^{M} f_{\theta_i}(x)$. A common uncertainty estimate is the predictive variance \(\sigma^2_{\text{ens}}(x) = \frac{1}{M} \sum_{i=1}^{M} \| f_{\theta_i}(x) - \bar{y}(x) \|^2\). Ensemble models have been shown to be robust to dataset shifts \cite{ovadia2019can}.

\subsection{Evidential Deep Learning}

Consider that we have observed targets $y_i$ drawn i.i.d. from a Gaussian distribution with unknown mean and variance $(\mu, \sigma^2)$, i.e., $(y_i, \cdots, y_N) \sim \mathcal{N}(\mu, \sigma^2)$.

From Bayesian probability theory, the “model evidence”, or marginal likelihood, is defined as the likelihood of an observation, $y_i$, given the evidential distribution parameters $m$, and is computed by marginalizing over the likelihood parameters $\theta$:

\begin{multline}
p(y_i|m) = \frac{p(y_i|\theta, m)p(\theta|m)}{p(\theta|y_i, m)}\\=\int_{\sigma^2=0}^{\infty} \int_{\mu=0}^{\infty} p(y_i | \mu, \sigma^2)p(\mu, \sigma^2 | m) d\mu d\sigma^2
\end{multline}


Computing the likelihood is often computationally intractable; however, if we place a \textit{Normal Inverse Gamma (NIG)} conjugate prior \cite{amini2020deep, ye2024uncertainty, gao2025comprehensive} on our Gaussian likelihood function, an analytical solution exists: 
\begin{align*}
\mu \sim \mathcal{N}(\gamma, \sigma^2v^{-1}), \hspace{2mm}  \sigma^2 \sim \Gamma^{-1}(\alpha, \beta), \\
p(y_i | m) = St(y_i; \gamma, \frac{\beta(1+v)}{v\alpha}, 2\alpha),
\end{align*}
where $\Gamma(\cdotp)$ is the gamma function, $m = (\gamma, v, \alpha, \beta)$, and $\gamma \in \mathbb{R}, \hspace{2mm} v > 0, \hspace{2mm} \alpha > 1, \hspace{2mm} \beta > 0$. Thus, it is possible to train a model with the form: $f_\theta(x) = \{  \gamma(x), \hspace{2mm} v(x), \hspace{2mm} \alpha(x), \hspace{2mm} \beta(x) \}$, where $\mathbb{E}[\mu] = \gamma(x) \hspace{0.5mm} \text{\tiny{(Prediction)}}$, and calculate the aleatoric and epistemic uncertainty as:

$$
\hspace{1.5mm} \mathbb{E}[\sigma^2] = \frac{\beta}{\alpha-1} \hspace{0.5mm} \text{\tiny{(Aleatoric)}}, \hspace{1.5mm} Var[\mu]=\frac{\beta}{v(\alpha-1)}\hspace{0.5mm} \text{\tiny{(Epistemic)}}
$$

\subsection{Gaussian Process Regression}
 
Gaussian Processes (GPs) are a class of non-parametric Bayesian methods that define a posterior distribution $p(f(\mathbf{x})\mid \mathbf{X},\mathbf{Y})$ over functions $f:\mathbf{X} \xrightarrow{} \mathbf{Y}$. Formally, a GP is any distribution over functions such that any finite set of function values has a joint multivariate Gaussian distribution (MVN)  \cite{GP_BigBook} \cite{KernelCookbook}: 

\begin{multline}
    f(\mathbf{x}) \sim\mathcal{GP}(m(\mathbf{x}),k(\mathbf{x},\mathbf{x}') \quad ; \\ \quad \{f(\mathbf{x}_1),f(\mathbf{x}_2),...,f(\mathbf{x}_n)\} \sim MVN(\mu, \Sigma).
\end{multline}

A GP is completely specified by its mean $m(\mathbf{x})$ and covariance $k(\mathbf{x},\mathbf{x}')$ functions, which characterize the prior distribution $p(f\mid \theta)$. The choice of covariance function, also called the \textit{kernel}, is fundamental as it encodes prior assumptions about the function's nature, such as smoothness, stationarity, or periodicity, enabling interpretability \cite{KernelCookbook}.

In a regression problem with a dataset $\mathcal{D}=\{\mathbf{x}_i,y_i\}^N$, GP can model the mapping $y=f(\mathbf{x}) + \varepsilon$ accounting for the noise in the observation $\varepsilon\sim N(0, \sigma^2_n)$ i.i.d. Gaussian noise. The GP's optimization (training) consists of tuning the kernel hyperparameters $\theta$ of the prior distribution $p(f\mid \theta)$, together with the noise variance $\sigma^2_n$, through a Bayesian model selection process via maximization of the marginal log-likelihood:

\begin{equation}
    \log p(\mathbf{y} \mid \mathbf{X}, \theta) = -\frac{1}{2} \mathbf{y}^T [K_y]^{-1} \mathbf{y} -\frac{1}{2} \log |K_y| -\frac{n}{2} \log 2\pi,
\end{equation}

where $K_y = K(\mathbf{X},\mathbf{X}) + \sigma^2_nI$ is the covariance matrix. This objective function naturally penalizes the model complexity, preventing overfitting, while ensuring the model fits the observed data. Once optimized, these hyperparameters define the predictive posterior distribution $p(y_* \mid \mathbf{x}_*, \mathcal{D}, \theta)$.

%% file: sections/Methodology.tex
\subsection{Uncertainty Jacobian Descent}
To enable recovery from OOD states using uncertainty estimates, we consider the vector-valued function $\mathbf{A} = \pi(x_t)$, where $x_t \in \mathcal{X} \subset \mathbb{R}^n$ is the observation (state), $\mathbf{A} \in \mathbb{R}^m$ is the action vector sent to a controller, and $\pi_\theta: \mathcal{X} \to \mathbf{U}$ is a learned policy, where $\mathbf{A} \in \mathbf{U} \subset \mathcal{R}^m$. Let $\Sigma_{\mathbf{A}}(x_t)$ denote the action uncertainty associated with the policy $\pi$ at observation $x_t$. We are primarily interested in the Jacobian matrix of the action uncertainty with respect to the observation. Suppose $\Sigma_{\mathbf{A}} : \mathbb{R}^n \to \mathbb{R}^m$ is continuously differentiable. 
Its Jacobian matrix $J_{\Sigma_{\mathbf{A}}}(x_t) \in \mathbb{R}^{m \times n}$ is defined as: 

\begin{multline}
    J_{\Sigma_{\mathbf{A}}}(x_t) = 
    \begin{bmatrix}
    \nabla \Sigma_{A_1}(x_t)^\top \\
    \nabla \Sigma_{A_2}(x_t)^\top \\
    \vdots \\
    \nabla \Sigma_{A_m}(x_t)^\top
    \end{bmatrix}
    = \\
    \begin{bmatrix}
    \frac{\partial}{\partial O_1} \Sigma_{A_1}(x_t) & \frac{\partial}{\partial O_2} \Sigma_{A_1}(x_t) & \cdots & \frac{\partial}{\partial O_n} \Sigma_{A_1}(x_t) \\[4pt]
    \frac{\partial}{\partial O_1} \Sigma_{A_2}(x_t) & \frac{\partial}{\partial O_2} \Sigma_{A_2}(x_t) & \cdots & \frac{\partial}{\partial O_n} \Sigma_{A_2}(x_t) \\
    \vdots & \vdots & \ddots & \vdots \\[4pt]
    \frac{\partial}{\partial O_1} \Sigma_{A_m}(x_t) & \frac{\partial}{\partial O_2} \Sigma_{A_m}(x_t) & \cdots & \frac{\partial}{\partial O_n} \Sigma_{A_m}(x_t)
    \end{bmatrix}
\end{multline}

This Jacobian provides a local first-order Taylor approximation of the action uncertainty around a given observation $x_t$. For a small update $\mathbf{y} \in \mathbb{R}^n$, Taylor's theorem yields  

\[
\Sigma_{\mathbf{A}}(x_t + \mathbf{y}) = \Sigma_{\mathbf{A}}(x_t) + J_{\Sigma_{\mathbf{A}}}(x_t) \cdot \mathbf{y} + o(\|\mathbf{y}\|).
\]

We aim to select an updated $\mathbf{y}$ that reduces the action uncertainty, especially when the agent operates outside its training distribution. Via the approximation, the update depends on $J_{\Sigma_{\mathbf{A}}}(x_t) \cdot \mathbf{y}$, motivating a Jacobian-based approach. Then, according to \cite{quinton2025jacobiandescentmultiobjectiveoptimization}, the uncertainty Jacobian descent update is \(\mathbf{y} = -\eta \, \mathcal{A}\!\left(J_{\Sigma_{\mathbf{A}}}(x_t)\right)\), where $\eta > 0$ is selected appropriately, and $\mathcal{A}(J): \mathbb{R}^{m \times n} \mapsto \mathbb{R}^n$ is an appropriately chosen aggregator function that should resolve ambiguity between different uncertainty dimensions. Iterating this update yields a recovery maneuver that follows the gradient of the action uncertainty, analogous to Jacobian descent. 

To apply this descent action on a robot requires mapping the observation-space increment $\mathbf{y}$ to a corresponding action space increment $\mathbf{w}$. Let the system dynamics be defined as \(x_{t+1} = f(x_t, u_t)\), where $u_t \in \mathcal{U} \subset \mathbb{R}^m$ is the control input sent to the robot. Then, the inverse dynamics with respect to the control input are $u_t = f^{-1}(x_t, x_{t+1})$, and the Jacobian descent update in robot action space becomes:

\begin{equation}
    \mathbf{w} = f^{-1}\left(x_t, x_t+y\right)
\end{equation}

For convenience, we define a compositional map $\mathcal{M}\!\left(\cdot\right): \mathbb{R}^{m \times n} \mapsto \mathbb{R}^m$ that combines the effects of the aggregator $\mathcal{A}$ and inverse dynamics $f^{-1}$ on the Jacobian.

\begin{equation}
    \mathbf{w} = f^{-1}\left(x_t, x_t+y\right) = \mathcal{M} \left(x_t\right)
\end{equation}

In this work, the aggregator is a task-coupling map selected from the known relationship between controllable action dimensions and uncertain observation dimensions. A practitioner should retain Jacobian rows/columns corresponding to uncertainty components that the robot can actively reduce, zero out dimensions that should not be used for recovery, and choose the sign so that the correction locally decreases the selected uncertainty. Alternatively, in section~\ref{sec:opt_aggreg} we will show how the aggregator can be automatically optimized based on policy rollouts.

\subsection{Control law $\kappa(\cdot)$}
We assume the learned policy $\pi_\theta$ provides a nominal action. When the model exhibits high epistemic uncertainty, we apply a gradient-based correction. The overall \emph{uncertainty-triggered recovery control law} is given by:

\begin{equation}
u_t = 
\begin{cases}
\pi_\theta(x_t), & \text{if } \sigma_{\text{epistemic}}(x_t) \leq \tau \\[1em]
-\eta \, \mathcal{A}\!\left(J_{\Sigma_{\mathbf{A}}}(x_t)\right), & \text{if } 
\sigma_{\text{epistemic}}(x_t) > \tau,
\end{cases}
\label{eq:control_law}
\end{equation}
where $\sigma_{\text{epistemic}}(x_t) = \left\lVert \Sigma_\mathbf{A} \right\rVert$, 
$\eta$ is a step size, and $\tau$ is a low uncertainty threshold.

For the purpose of reachability analysis, we abstract Eq. \eqref{eq:control_law} into a single control law: \(u_t = \kappa(x_t)\), 
where $\kappa$ implicitly encodes the uncertainty-triggered gradient minimization logic. Let $\tau_{\text{low}}$ be a threshold below which we consider the policy trustworthy. The \emph{low-uncertainty region} and the \emph{high-uncertainty region} are defined as:

\begin{multline}
\mathcal{X}_{\text{low}} = \left\{ x \in \mathcal{X} \;\middle|\; \sigma_{\text{epistemic}}(x) \leq \tau_{\text{low}} \right\}, \hspace{4mm}\\
\mathcal{X}_{\text{recover}} = \left\{ x \in \mathcal{X} \;\middle|\; \sigma_{\text{epistemic}}(x) > \tau \right\}.
\end{multline}

We now formalize the computation of the Backward Reachable Tube (BRT) for the proposed uncertainty-triggered gradient-minimizing control law \cite{HJR_8263977}. Under the assumed known dynamics, fixed thresholds, differentiable uncertainty field, and selected recovery controller $\kappa$, this BRT characterizes the set of states from which applying the recovery controller is certified to drive the system into the low-uncertainty region within a finite horizon.

We define the value function $V(x,t)$ for $t \in [-K, 0]$, where $K > 0$ is a convergence time horizon, as the solution to:

\begin{equation}
\frac{\partial V}{\partial t}(x,t) =
\begin{cases}
0, &
\nabla_x V \cdot f(x,\kappa(x)) \ge 0, \\[2pt]
\nabla_x V \cdot f(x,\kappa(x)), &
\text{otherwise}.
\end{cases}
\label{eq:pde_piecewise}
\end{equation}

with terminal condition $V(x,0) = \ell_{\text{target}}(x)$. Here  $\ell_{\text{target}}(x)$ is a signed-distance function for $\mathcal{X}_{low}$, and the zero sublevel set of $V(x,-K)$ defines the BRT $\mathcal{R}_K $. Our approach assumes that the training data are collected only from safe operating conditions. Consequently, low epistemic uncertainty serves as a proxy for nominally safe operation. We define \(
\mathcal{X}_{\text{low}}=
\left\{
x\in\mathcal{X}
\;\middle|\;
\sigma_{\text{epistemic}}(x)\le\tau_{\text{low}}
\right\}, \hspace{3mm} \mathcal{X}_{\text{recover}}= \bar{\mathcal{X}}_{\text{low}}
\).

\textbf{Goal:} For any initial state $x_0 \in \mathcal{X}_{\text{recover}} \cap \mathcal{R}_K$, applying the recovery control law $\kappa(x_t)$ sequentially for $t=0,\dots,K-1$ should drive the system into the low-uncertainty set $\mathcal{X}_{\text{low}}$ within $K$ time steps. That is, there exists a $k \le K$ such that $x_k \in \mathcal{X}_{\text{low}}$. States outside $\mathcal{R}_K$ are not claimed to be certified by the HJ analysis. See Algorithm~\ref{alg:runtime_decision} for the proposed methodology.

\begin{algorithm}[htbp]
\caption{Proposed uncertainty recovery}
\label{alg:runtime_decision}
    \begin{algorithmic}[1]
        \Require Current state $x_t$, precomputed BRT $\mathcal{R}_K$, uncertainty threshold $\tau$, time horizon $K$
        \Ensure Control action $u_t$
        \State Compute epistemic uncertainty $\sigma(x_t)$
        \If{$\sigma(x_t) \le \tau$}
            \State $u_t \gets \pi_\theta(x_t)$ \Comment{Low uncertainty: trust nominal policy}
        \Else
            \If{$x_t \in \mathcal{R}_K$}
                \State $u_t \gets \kappa(x_t) = f^{-1}\left(x_t, x_t+y\right) = \mathcal{M} \left(x_t\right)$\Comment{Gradient-minimizing action (guaranteed recovery)}
            \Else
                \State $u_t \gets \kappa_{\text{safe}}(x_t)$ 
                \Comment{Fallback: emergency stop, safe pose, alert user}
            \EndIf
        \EndIf
        
    \Return $u_t$
    \end{algorithmic}
\end{algorithm}

%% file: sections/Experiment.tex
We conduct simulated and real-robot experiments: the first experiment uses a simplified toy environment, the \textbf{Particle Integrator}, to validate our hypothesis and the proposed methodology, followed by a physical robotic setup experiment, i.e., the \textbf{robot peg-transfer} and the \textbf{robot torque-aware peg-in-hole task}. The physical setup comprises one UR5e robot with a Hand-E gripper, and we conduct the experiments on the Cranfield Assembly Benchmark. For each experiment, we collect $N = 20$ demonstrations, $\mathcal{D} = \{ \mathbf{x}_i, y_i \}_{i=1}^N$, each consisting of a sequence of states and actions. Using this dataset $\mathcal{D}$, we train three distinct models, each employing a different uncertainty representation: 1) Deep Ensemble Model, 2) Gaussian Process (GP), 3) Evidential Deep Learning Model (EDL). These models are selected to study how the choice of uncertainty representation affects the proposed Jacobian gradient-based recovery strategy. To evaluate our trained models, we calculate the success rate by running inference over 1000 simulation episodes and 25 real-robot episodes. The effectiveness of the recovery strategy is evaluated \textbf{1) In Distribution (ID)} with no perturbation applied, \textbf{2) Out Of Distribution (OOD)} with perturbation applied, but with no recovery strategy, \textbf{3) OOD with uncertainty gradient} ($-\nabla \Sigma_{A}(x_t)$)\cite{reichlin2022manifoldrecoveringoutofdistributionstates} as recovery action, and \textbf{4) OOD with Uncertainty Jacobian} with aggregator ($-\mathcal{M}\left(x_t\right)$) as recovery action.

\begin{figure}
  \centering
  \includegraphics[width=1.0\linewidth]{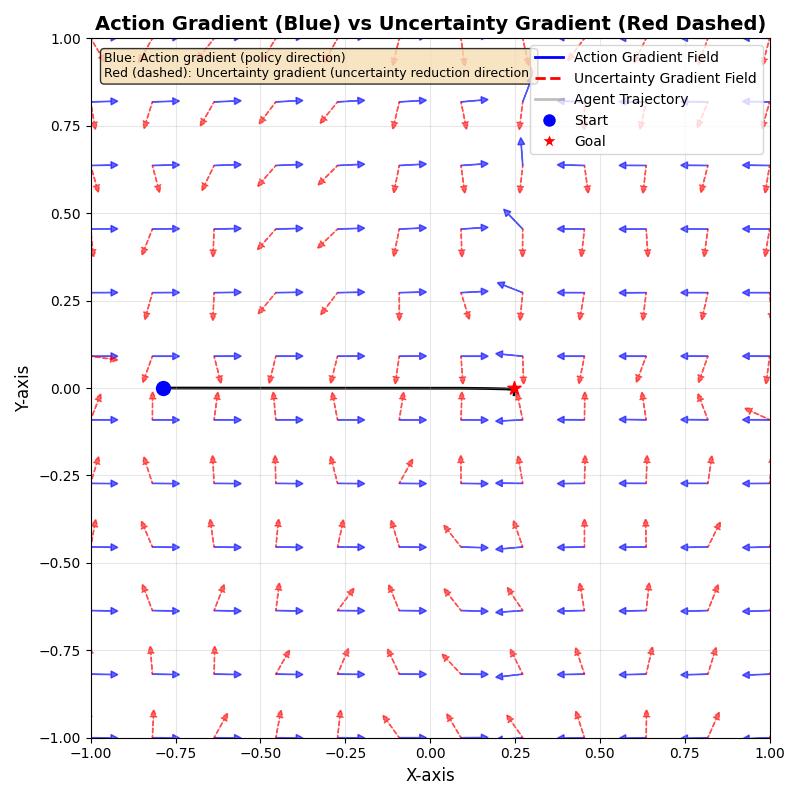}
    \caption{\textbf{Experiment 1: Particle Integrator.}
    The agent (blue) must reach the goal (red). Blue arrows show the policy action field, while red arrows show the uncertainty gradient field. Successful recovery requires $-\nabla_x \sigma(x)$ to point toward the in-distribution region.}
      \label{fig:particle_integrator_env}
\end{figure}

\begin{figure}
  \centering
  \includegraphics[width=1.0\linewidth]{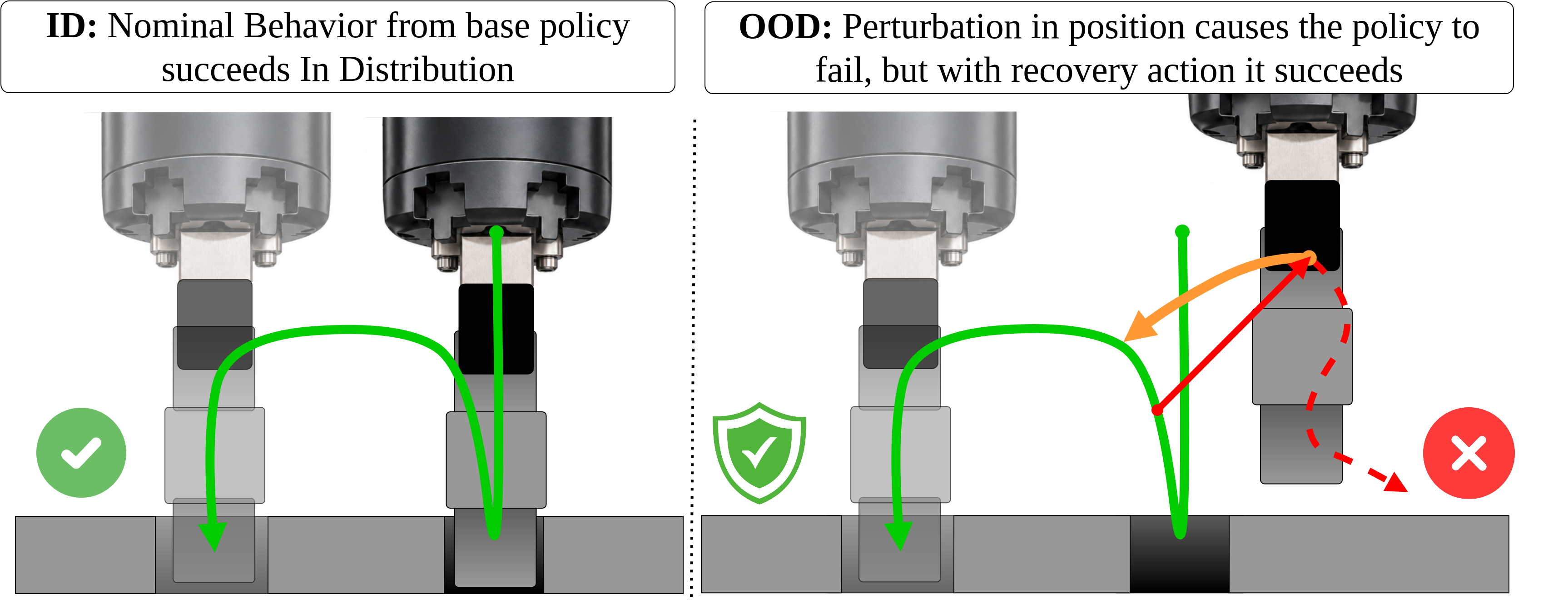}
    \caption{\textbf{Experiment 2: Peg-transfer task.} A UR5 robot transfers a peg between holes using the Cranfield Benchmark. Green indicates the nominal policy trajectory, red indicates an external perturbation that pushes the system out of distribution and causes failure, and orange indicates the recovery action that guides the system back toward the in-distribution region.}
  \label{fig:peg_transfer_env}
\end{figure}


\begin{figure}
\centering
\begin{subfigure}[t]{0.49\textwidth}
\centering
\includegraphics[width=\linewidth]{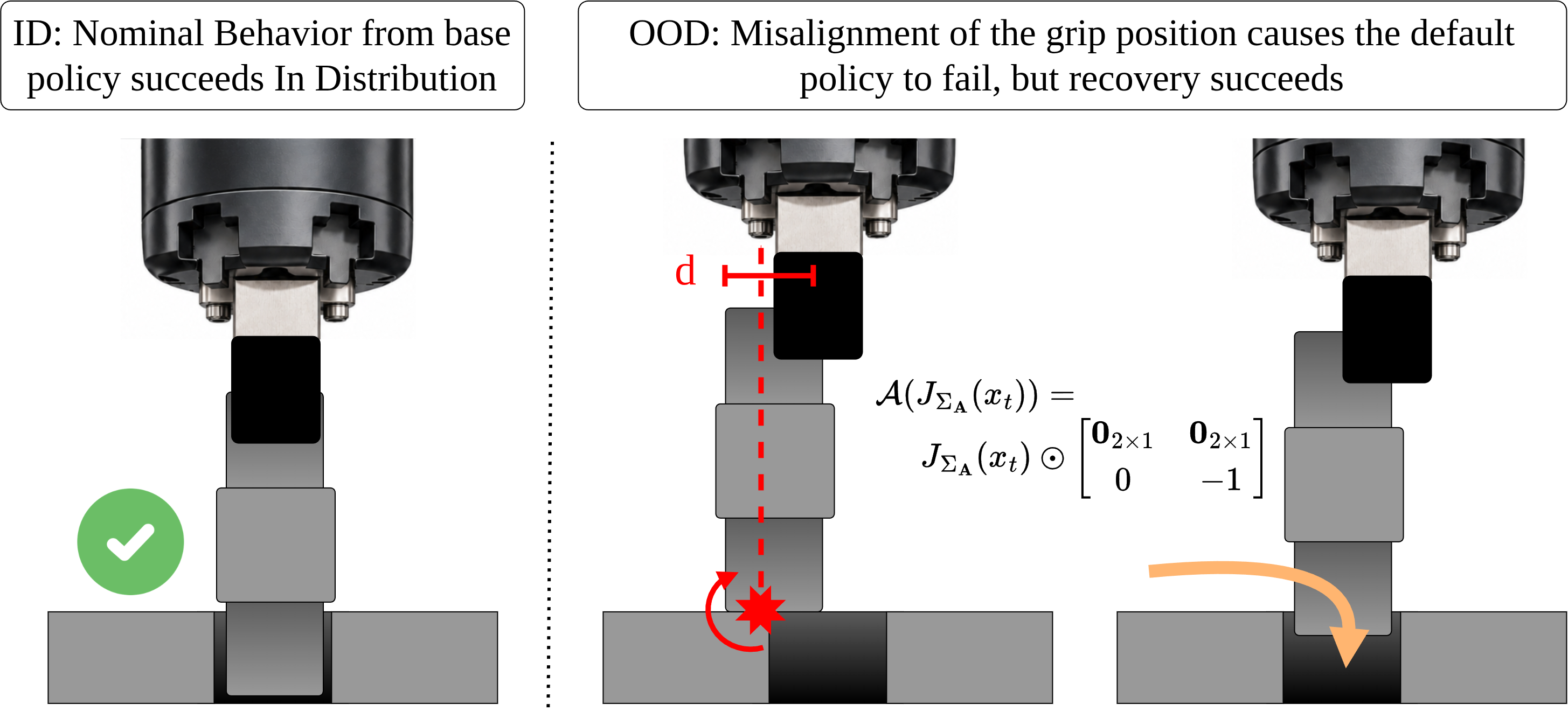}
\caption{\textbf{Torque-aware Peg-In-Hole task.}
The robot executes a nominal insertion policy while continuously applying force in the $z$-direction.
A grasp-point misalignment shifts the peg relative to the target hole and induces an OOD state during insertion. The green arrow shows the nominal action, the red arrow shows the applied perturbation, and the orange arrows show the resulting recovery action.}
\label{fig:Peg-In-Hole_env}
\end{subfigure}
\begin{subfigure}[t]{0.49\textwidth}
    \centering
    \includegraphics[width=\linewidth]{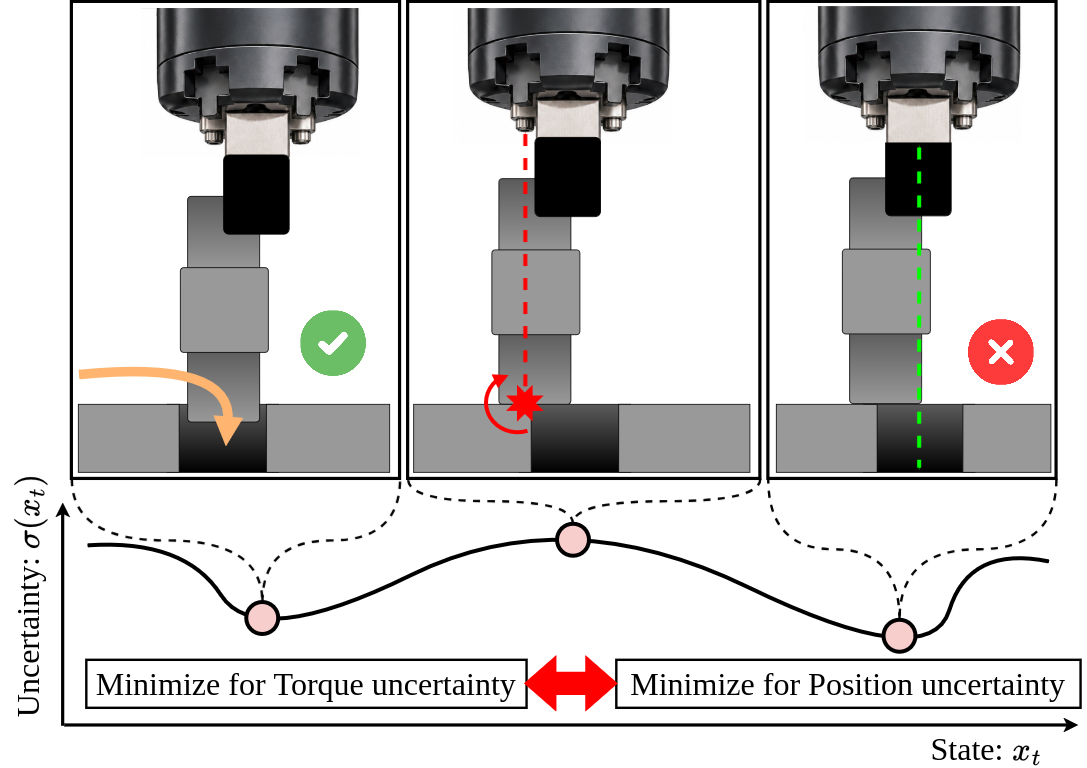}
    \caption{\textbf{Competing uncertainty objectives.}
    The grasp misalignment introduces uncertainty in both Cartesian position and wrist torque. 
    These objectives cannot be minimized simultaneously: reducing torque uncertainty requires moving away from the nominal Cartesian target, while minimizing positional uncertainty preserves the undesired torque. A naive recovery based on the total uncertainty gradient, $-\nabla \Sigma_{\mathbf{A}}$, produces conflicting recovery directions. The uncertainty Jacobian separates the individual uncertainty terms, and the aggregator $\mathcal{M}(x_t)$ selects the torque-related component to define a single recovery objective.}
    \label{fig:Peg-In-Hole_env_multi-objective}
\end{subfigure}

\caption{\textbf{Experiment 3:} Torque-aware Peg-In-Hole experiment and multi-objective uncertainty recovery.}
\label{fig:Peg-In-Hole}

\end{figure}

\subsection{\textbf{How does the uncertainty representation influence recovery from OOD states and, thereby, the ability to recover?}}

To build intuition for how uncertainty should be represented and interpreted, we first consider the Particle Integrator environment as a simple, controlled setting in which we can examine the uncertainty landscape directly.

The Particle Integrator environment is defined on a continuous state space $\mathcal{S} \subseteq \mathbb{R}^2$, bounded by $[-1, 1]$ in each dimension. See Fig.~\ref{fig:particle_integrator_env}. An agent is characterized by its state $\mathbf{x}_{\text{agent}} \in \mathbb{R}^2$, and a goal by $\mathbf{x}_{\text{goal}} \in \mathbb{R}^2$. The full observation is the concatenated vector: \(x_t = [\mathbf{x}_{\text{agent}},\; \mathbf{x}_{\text{goal}}]^T \in \mathbb{R}^4\). We define an aggregator $\mathcal{M}(x_t) = \sum_{j} \left( J_{\Sigma_{\mathbf{A}}}(x_t) \odot \left[ \mathbf{I}_2 \quad\mathbf{0}_2\right] \right)_{:j}$ where $\odot$ denotes the Hadamard products. To facilitate controlled analysis of OOD behavior, define ID by constraining the motion to a one-dimensional subspace. Specifically, we impose: \(\mathbf{x}_{\text{agent}} = [x_a,\; 0],\quad \mathbf{x}_{\text{goal}} = [x_g,\; 0]\). The environment allows us to systematically define in-distribution (ID), i.e., $x_a, x_g \in [-1, 1] \subset \mathbb{R}$, reducing the effective observation to $x_t = [x_a, 0, \; x_g, 0] \in \mathbb{R}^4$, and OOD regions, i.e., $x_a,y_a \sim \mathcal{U}(-1,1)$. Let $\mathcal{D}_{\text{train}}$ denote the training distribution. For evaluation, we deliberately query states outside $\mathcal{D}_{\text{train}}$ to trigger OOD conditions. See Tab.~\ref{tab:Scenario_Particle_Integrator}.



\begin{figure*}
  \centering
  \includegraphics[width=1.0\linewidth]{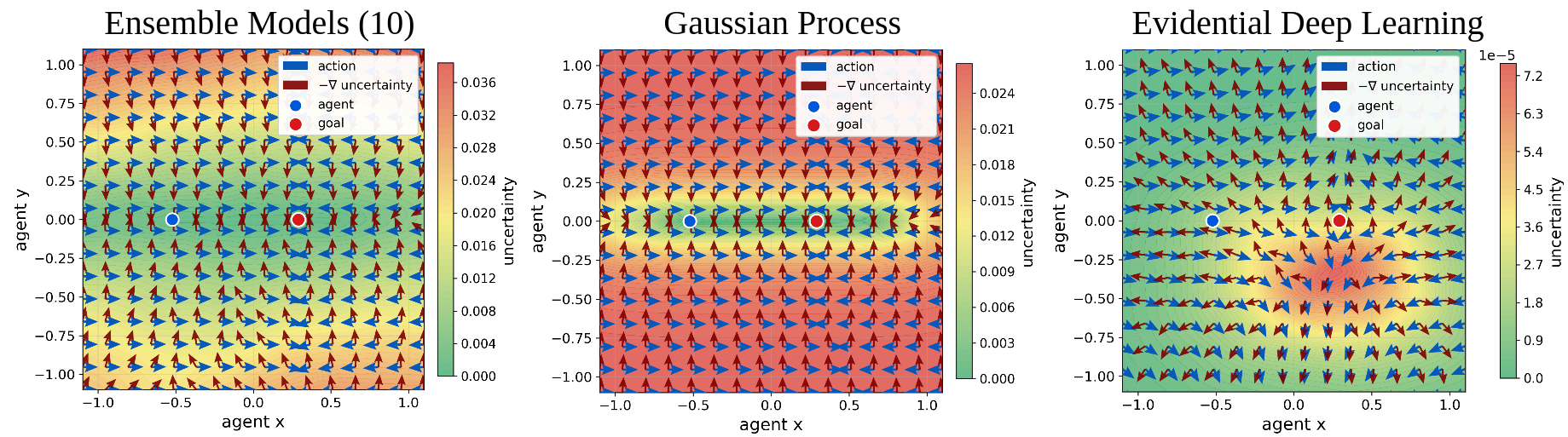}
  \caption{\textbf{Action and uncertainty gradient fields for the Particle Integrator task.} Comparison of an ensemble of 10 models, a Gaussian process (GP), and an evidential deep learning (EDL) model. The figure shows the learned action field together with the corresponding uncertainty gradient field. Ensemble and GP produce structured uncertainty landscapes in which $-\nabla_x \sigma(x)$ points toward the in-distribution region, enabling recovery from OOD states, whereas EDL does not.}
  \label{fig:action_uncertainty_fields_all}
\end{figure*}

While all methods degrade under OOD perturbations, the uncertainty landscape produced by the ensemble model and GP enables uncertainty descent-based recovery, reaching 58\% and 77\% success, respectively, compared with 2\% without recovery. In contrast, EDL achieves 87\% ID success but only 0-1\% in OOD. 
Analyzing the uncertainty gradient field \(\nabla_x \sigma(x)\) as depicted in Fig.~\ref{fig:action_uncertainty_fields_all} highlights the importance of a well-structured uncertainty space, i.e., the gradient of uncertainty points away from the in-distribution center so that \( -\nabla_x \sigma(x) \) is a descent direction pointing toward the in-distribution region, yielding
\[
    \mathbb{E}_{x \sim p_{\mathrm{ID}}}[\sigma(x)]
    \;<\;
    \mathbb{E}_{x \sim p_{\mathrm{OOD}}}[\sigma(x)].
\]

This does not hold for the EDL uncertainty landscape, explaining the low performance during recovery. This motivates using the ensemble and GP representations in the subsequent real-robot experiments.

\begin{figure}
  \centering
  \includegraphics[width=1.0\linewidth]{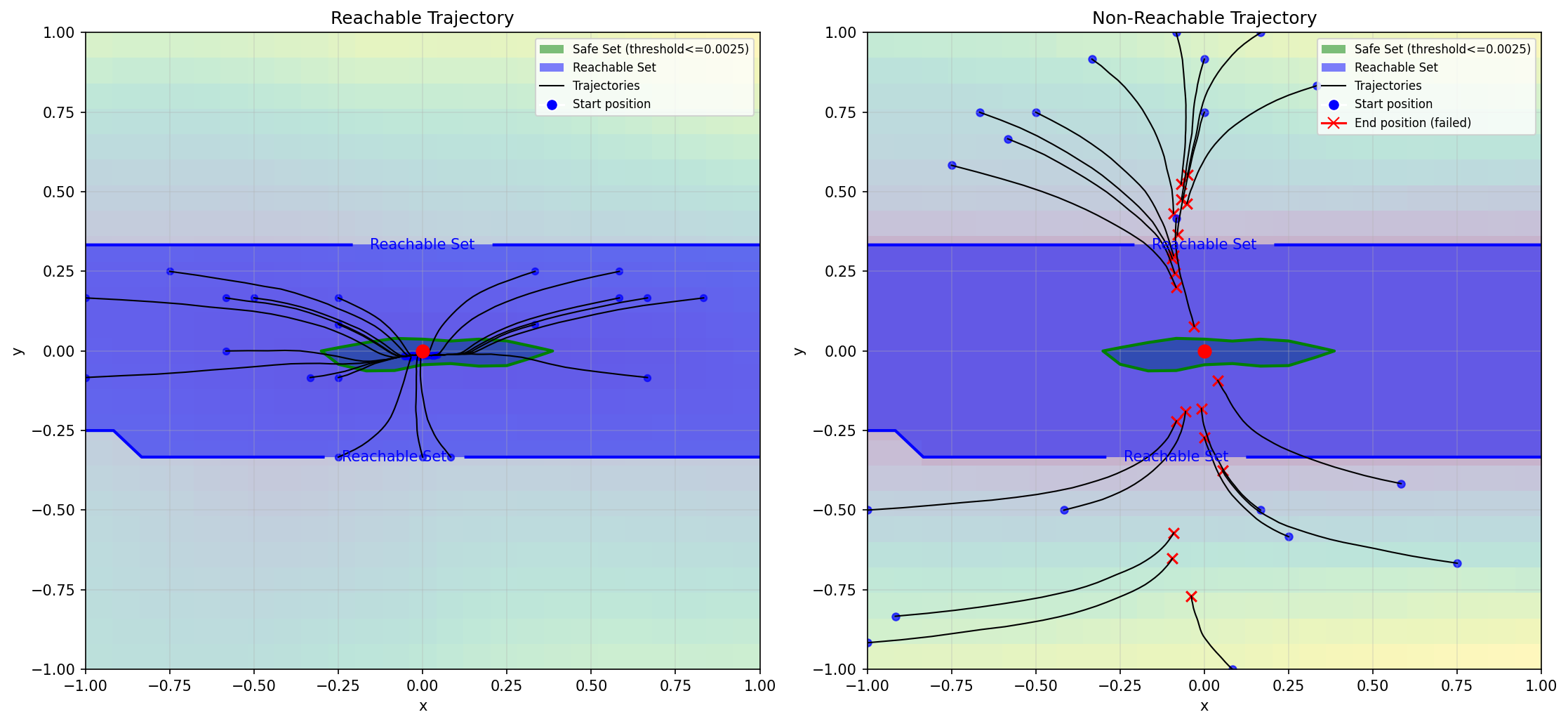}

\caption{\textbf{Uncertainty boundary and HJA safety set for the Particle Integrator task.} The uncertainty estimate $\sigma(x)$ defines the boundary between low- and high-uncertainty regions, while the Hamilton-Jacobi analysis identifies the corresponding "safety set" $\tau_{low}$ and reachable sets $\mathcal{R_K}$.}
\label{fig:safety_set_particle_integrator}
\end{figure}

In Fig.~\ref{fig:safety_set_particle_integrator}, the safety set \(\mathcal{S}\) and reachable set \(\mathcal{R}\) are computed using the estimated uncertainty \(\sigma(x)\) derived from a trained base policy \(\pi_\theta(\cdot)\).

\begin{table}[htbp]
\caption{Particle Integrator task with $y=0$, success rate for 100 roll-outs for three trials, ID, OOD, OOD w/ Recovery, compared across three different architectures with uncertainty quantification. A threshold of 0.1 distance from the goal is a success. $\eta = 10$, $\tau = 0.001$}
\label{tab:Scenario_Particle_Integrator}
\begin{center}
\begin{tabular}{llll}
\hline
Scenario: Particle Integrator                                               & EM (10)           & GP                      & EDL   \\ \hline
In Distribution                                                             & 100\% \tiny{(100/100)}        & 85\% \tiny{(85/100)}            & 87\% \tiny{(87/100)} \\
OOD w/o Recovery                                            & 2\% \tiny{(2/100)}            & 2\% \tiny{(2/100)}            & 5\% \tiny{(5/100)} \\
Recovery: $\nabla \Sigma_{A}(x_t)$                         & 40\% \tiny{(40/100)}          & 19\% \tiny{(19/100)}           & 1\% \tiny{(1/100)} \\
Recovery: $\mathcal{M(\cdot)}$                  & 58\% \tiny{(58/100)}          & 77\% \tiny{(77/100)}           & 0\% \tiny{(0/100)} \\
\hline
\end{tabular}
\end{center}
\end{table}

\subsection{\textbf{How can uncertainty-based gradient descent be used as a recovery strategy for a real robotic system?}}
Having examined the uncertainty landscape in a simple environment, we investigate whether the same principles remain useful when transferred to a physical robotic system. In this experiment, a UR5 robotic arm equipped with a Hand-E gripper performs a peg-transfer task using the Cranfield Benchmark as the object of interest. As illustrated in Fig.~\ref{fig:peg_transfer_env}, the task requires transferring a peg from one hole to another.
The system dynamics are given by the discrete-time control law: \(\mathbf{x}_{t+1} = f(\mathbf{x}_t, \mathbf{u}_t),\) where $\mathbf{x}_t \in \mathbb{R}^4$ denotes the robot's state (end-effector position and gripper) at time $t$, $\mathbf{u}_t \in \mathbb{R}^4$ is the control input (action), and $f: \mathbb{R}^4 \times \mathbb{R}^4 \to \mathbb{R}^4$ describes the evolution of the robot under the applied control. In our case, the dynamics are one-to-one in translation; consequently, the aggregator used to apply the recovery control law (see Eq. \ref{eq:control_law}) is defined as: $ \mathcal{M}(x_t) = \sum_{j}
\left( J_{\Sigma_{\mathbf{A}}} \odot 
\begin{bmatrix}
\mathbf{1}_{2\times 3} & \mathbf{0}_{2\times 1}
\end{bmatrix}
\right)_{:,j}$. 
An oracle policy using point-to-point linear motion autonomously collects demonstration data, which is then used to train the base policy model. To induce OOD scenarios, the robot's pose is perturbed twice during execution with random Cartesian offsets $\mathbf{x}, \mathbf{y} \sim \mathcal{U}(-0.04, 0.04)$ m, $\mathbf{z} \sim \mathcal{U}(0.008, 0.018)$ m. In order to succeed, the system must therefore recover from both perturbations. Tab.~\ref{tab:Scenario_Robot_translation_recovery} shows that while the base policies achieve perfect success in-distribution and fail entirely without recovery, both recovery strategies restore performance to $72\%$ across architectures. In this case, disambiguating uncertainty terms through the uncertainty Jacobian does not improve the recovery policy, as the task is single-objective; i.e., following the uncertainty gradient does not introduce another increasing term that is conflicting. In the next experiment, we will consider the conflicting uncertainty term case.


\begin{table}[htbp]
\caption{Peg-transfer task, success rate for 25 rollouts for three trials, ID, OOD, OOD w/ Recovery, compared across three different architectures with uncertainty quantification.}
\label{tab:Scenario_Robot_translation_recovery}
\begin{center}
\begin{tabular}{lll}
\hline
Scenario: Robot translation recovery        & EM (10)   & GP                \\ \hline
In Distribution      & 100\% \tiny{(25/25)}              & 100\% \tiny{(25/25)}                  \\
OOD w/o Recovery    & 0\% \tiny{(0/25)}              &  0\% \tiny{(0/25)}                  \\
Recovery: $\nabla \Sigma_{A}(x_t)$     & 72\% \tiny{(18/25)}              & 72\% \tiny{(18/25)}              \\
Recovery: $\mathcal{M(\cdot)}$      & 72\% \tiny{(18/25)}              & 72\% \tiny{(18/25)}              \\ 
\hline
\end{tabular}
\end{center}
\end{table}

\subsection{\textbf{How can the Uncertainty-Jacobian be used to disambiguate between competing sources of uncertainty?}}
In this experiment, the robot controller continuously applies a force in the z-direction (See Fig. \ref{fig:Peg-In-Hole_env}). The system dynamics are similarly given by \(\mathbf{x}_{t+1} = f(\mathbf{x}_t, \mathbf{u}_t)\), where the policy's observation space $\mathbf{x}_t = [\mathbf{p}_t^\top, \boldsymbol{\tau}_t^\top]^\top \in \mathbb{R}^3$ is the robot's state, consisting of Cartesian position $\mathbf{p}_t=[x,y]\in \mathbb{R}^2$ and wrist torque in $x$, $\boldsymbol{\tau}_t \in \mathbb{R}$, and $\mathbf{u}_t = [\Delta x, \Delta y] \in \mathbb{R}^2$ is the control input consisting of the relative translation. The policy learns to direct the peg based on translation in $x$ and $y$ by acting on $\mathbf{p}_t$.

To induce OOD, a misalignment is applied to the peg's nominal grasp point, altering the relative hole position. This grasp point is shifted with bi-modal  $\mathbf{y} \sim \mathcal{U}(-0.008, -0.004)$ m and $\mathbf{y} \sim \mathcal{U}(0.004, 0.008)$ m. The experiment showcases how to handle non-one-to-one mappings in uncertainty and how competing uncertainties can arise: due to the misalignment, when the policy reaches $\mathbf{p}_{\text{desired}}$, it will observe an unforeseen torque; yet, recovering in torque space increases uncertainty in Cartesian space, as minimizing $\|\boldsymbol{\tau} - \boldsymbol{\tau}_{\text{desired}}\|$ conflicts with maintaining $\mathbf{p}_t$ near the hole center. To mitigate this conflict, the aggregator $
 \mathcal{M}(x_t)= \sum_{j} \left(
    J_{\Sigma_{\mathbf{A}}}(x_t) \odot 
    \begin{bmatrix}
    \mathbf{0}_{1\times 3}\\
    0\;0\;-1
    \end{bmatrix}
        \right)_{:,j}
$ collapses multiple objectives into a single one (See Fig. \ref{fig:Peg-In-Hole_env_multi-objective}): reducing uncertainty in the torque dimensions enables task completion using the recovery update in Eq. \eqref{eq:control_law}. 

Tab.~\ref{tab:Scenario_Robot_torque-aware_Peg-In-Hole_recovery} shows that while both base policies achieve perfect in-distribution success, the \emph{naive} gradient-based recovery ($-\nabla\Sigma_A$) fails to improve over the no-recovery baseline, whereas the Jacobian-based recovery ($-\,\mathcal{M}(x_t)$) restores success to $76\%$ (EM) and $52\%$ (GP).


\begin{table}[htbp]
\caption{Torque-aware Peg-In-Hole task, success rate for 25 rollouts for three trials, ID, OOD, OOD w/ Recovery, compared across three different architectures with uncertainty quantification.}
\label{tab:Scenario_Robot_torque-aware_Peg-In-Hole_recovery}
\begin{center}
\begin{tabular}{lll}
\hline
Scenario: Robot Torque-aware Peg-In-Hole        & EM (10)   & GP                 \\ \hline
In Distribution    & 100\% \tiny{(25/25)}              & 100\% \tiny{(25/25)}                  \\
OOD w/o Recovery    & 12\% \tiny{(3/25)}              &  16\% \tiny{(4/25)}                  \\
Recovery: $\nabla \Sigma_{A}(x_t)$  & 8\% \tiny{(2/25)}              & 4\% \tiny{(1/25)}               \\
Recovery: $\mathcal{M}\left(x_t\right)$     & 76\% \tiny{(19/25)}              & 52\% \tiny{(13/25)}               \\
\hline
\end{tabular}
\end{center}
\end{table}

\subsection{\textbf{How can the aggregator be designed automatically, and what effect does it have on the performance?}}
\label{sec:opt_aggreg}
For systems with simple or known dynamics, an appropriate aggregator $\mathcal{M}$ can often be specified analytically or designed using domain knowledge. However, hand-designing an aggregator becomes increasingly challenging as system dynamics and uncertainty structure grow more complex, as in visuomotor policies. This motivates automatically designing $\mathcal{M}$ by directly optimizing its parameters with respect to recovery performance. In particular, we consider learning the aggregator from the uncertainty landscape such that the resulting recovery policy maximizes the empirical probability of successful recovery. The specific parameterization of $\mathcal{A}$ depends on the structure of $\mathcal{M}$ and the corresponding uncertainty representation. We investigate two derivative-free optimization methods for learning $\mathcal{M}$: the Cross-Entropy Method (CEM) \cite{deboer2005tutorial} and Bayesian Optimization of Combinatorial Structures (BOCS) \cite{baptista2018bayesianoptimizationcombinatorialstructures}. For both methods, we compare the learned aggregators against a hand-designed baseline. The optimization has the following ternary $(\mathcal{I}_n, \mathcal{P}, \mathcal{N})$ parameters: $\mathcal{I}_n$: How many iterations for the optimization. $\mathcal{P}$: Candidate aggregator number per iteration. $\mathcal{N}$: Total episodes per candidate aggregator for reward evaluation. For the Particle Integrator we used $(\mathcal{I}_n = 5, \mathcal{P} = 30, \mathcal{N}=100)$ and for the Peg-In-Hole environment, we used $(\mathcal{I}_n = 5, \mathcal{P} = 6, \mathcal{N}=8)$. See Tab.~\ref{tab:aggregator-opt}.





\begin{table}[htbp]
\centering
\caption{Recovery performance using hand-designed and automatically optimized aggregators. Success rates are evaluated over 100 rollouts for the Particle Integrator and 25 rollouts for the Torque-aware Peg-In-Hole task. CEM and BOCS optimize a ternary parameterization of $\mathcal{M}$.}
\label{tab:aggregator-opt}

\begin{tabular}{lcc}
\hline
\textbf{Aggregator} 
& Particle Integrator 
& Torque-aware Peg-In-Hole \\
\hline
Hand-designed  & 58\% (58/100) & 76\% (19/25) \\
CEM (ternary)  & 60\% (60/100) & 64\% (16/25) \\
BOCS (ternary) & 53\% (53/100) & 56\% (14/25) \\
\hline
\end{tabular}
\end{table}

%% file: sections/Limitations.tex

The main limitation of our work is that we assume knowledge of the system dynamics, which we can encode into the aggregator, $\mathcal{M}$. We have shown how the dynamics model and aggregator could be learned, as in \cite{reichlin2022manifoldrecoveringoutofdistributionstates, sun2025latent, seo2025uncertaintyawarelatentsafetyfilters}; however, if both models are trained on the same data, the dynamics model's predictions will be OOD when the policy is OOD. Thus, some approaches assume that the dynamics model exhibits stronger generalization \cite{sun2025latent}. The same assumption also holds for the HJ reachability analysis; some methods have therefore studied how to compute reachability for unknown dynamics or uncertainty, or update it online based on new dynamics data \cite{shafa2022reachability,kurzhanski2002reachability,ornik2020guaranteed,herbert2021scalable}. Another limitation is that learning the dynamics and aggregator is cumbersome because it requires a large amount of real-life rollouts, which can be infeasible or unsafe in practice. 

Finally, we have validated our approach only on real robotics tasks with low-dimensional observation and action spaces. Future work should extend the formulation to also consider visuomotor policies. 
Jacobian descent holds generally for arbitrary $m$ and $n$. For large $n$, e.g., the latent space of a visual encoder, defining an aggregator can be difficult. Here, the Jacobian descent algorithm assumes strong continuity in the latent space. Thus, regularization of the geometry of the latent space is required; here, we could exploit the regularization in, e.g., Variational Auto-Encoders, which have been shown to enforce a Riemannian manifold-like structure on the latent space \cite{arvanitidis2018latent}.
Alternatively, instead of the latent space of a visual encoder, one could define $\mathcal{X}$ based on PCA of the embedding space of the visual encoder, as in Keypoint-Imitation-Learning. Policy recovery has already been applied to such a setup \cite{gao2025outofdistributionrecoveryobjectcentrickeypoint}, but has not considered dimensional uncertainty disambiguation. Our future work will explore this.

%% file: sections/Conclusion_and_Discussion.tex
In this paper, we introduced a method for policy recovery under OOD conditions using Jacobian descent toward lower-uncertainty regions. Across multiple simulation and real-robot experiments, we demonstrated a significant increase in success rate in OOD scenarios without gathering corrective data or retraining. Through a comparison study on three uncertainty representation methods, we showed that, while both the Ensemble and Gaussian Process (GP) models exhibit a performance increase of 60\%-70\%, the Evidential Deep Learning (EDL) model does not show a comparable improvement, as its gradient field is discontinuous and does not converge from OOD to ID states. Additionally, by treating the problem as Jacobian descent instead of gradient descent and defining an appropriate aggregator function, we can disambiguate among conflicting uncertainty dimensions and recover successfully where gradient descent fails. We showed how Hamilton-Jacobi reachability analysis can calculate the safety set for which our recovery policy will lead the system back to ID in finite time. Finally, we demonstrated that, as an alternative to manually designing the aggregator, it can be optimized automatically based on policy rollouts using CEM or BOCS.